\documentclass{article}

\usepackage{arkevo_arxiv}
\usepackage[utf8]{inputenc}
\usepackage[T1]{fontenc}
\usepackage{microtype}
\usepackage[font=small,labelfont=bf]{caption}
\usepackage{subcaption}
\usepackage{graphicx}
\usepackage{wrapfig}
\usepackage{booktabs}
\usepackage{multirow}
\usepackage{array}
\usepackage{amsmath,amssymb,amsfonts,bm}
\usepackage{enumitem}
\usepackage{placeins}
\usepackage{fontawesome5}
\usepackage[most]{tcolorbox}
\definecolor{findingcolor}{HTML}{145B8A}
\newtcolorbox[auto counter]{findings}{
  colback=arktint,
  colframe=findingcolor!85,
  fonttitle=\bfseries,
  title=Findings~\thetcbcounter.,
  breakable
}
\usepackage[numbers,sort&compress]{natbib}
\usepackage[breaklinks,colorlinks,allcolors=arkblue]{hyperref}
\usepackage[noabbrev,nameinlink]{cleveref}

\Crefname{section}{Section}{Sections}
\Crefname{table}{Table}{Tables}
\crefname{section}{Sec.}{Secs.}
\crefname{table}{Table}{Tables}
\crefname{figure}{Fig.}{Figs.}
\crefname{equation}{Eq.}{Eqs.}
\crefname{appendix}{Appendix}{Appendices}

\setlist[itemize,1]{leftmargin=18pt,itemsep=2.5pt,topsep=2pt}
\setlist[enumerate,1]{leftmargin=18pt,itemsep=2.5pt,topsep=2pt}
\title{%
  \arkevoicon[0.030\textwidth]\hspace{0.35em}%
  Toy Challenge: How Well Have Visual Agents\\
  Mastered Basic Action Abilities?%
}

\author{%
  Tongxu Luo$^{1,2\ast}$,\;
  Jiaxi Bi$^{1,2,3\ast\dagger}$,\;
  Zilong Huang$^{4\ast}$,\;
  Yuxuan Cheng$^{2\ast}$,\;
  Chenglong Shi$^{5\ast}$,\;
  Yuxin Chen$^{1,6\ast}$,\\
  Yi Zhang$^{1}$,\;
  Minghao Wu$^{1,2}$,\;
  Ziang Ye$^{1}$,\;
  Tianjie Ju$^{1}$,\;
  Aiden Lin$^{1}$,\;
  Guo Zhu$^{1,2}$,\;
  Chenming Xu$^{1,2}$,\;
  Hejia Zhang$^{1,2}$,\;
  Shengnan Chen$^{1,2}$,\;
  Yibo Zhang$^{1}$,\;
  Shuyi Zhang$^{1}$,\;
  Hao Qin$^{2}$,\;
  Fan Bu$^{2}$,\;
  Longtai Xie$^{1}$,\;
  Xiaotong Zhang$^{3}$,\;
  Fei Xiong$^{1}$,\;
  Benyou Wang$^{2\ddagger}$,\;
  David Tang$^{1,2\ddagger}$,\;
  Xierui Song$^{1\ddagger}$%
}

\affiliations{%
  $^{1}$Arkevo AI \quad
  $^{2}$The Chinese University of Hong Kong, Shenzhen \quad
  $^{3}$USTB\\
  $^{4}$Sun Yat-sen University \quad
  $^{5}$Peking University, Shenzhen \quad
  $^{6}$National University of Singapore%
}

\contributions{%
  $^{\ast}$Equal contribution \quad
  $^{\dagger}$Work done during an internship at Arkevo AI \quad
  $^{\ddagger}$Corresponding authors%
}

\projectlinks{%
  \faIcon{github}\;\textcolor{arkblue}{\href{https://github.com/bijiaxihh/Toy-Challenge}{Code \& Benchmark}} \qquad
  \faIcon{globe}\;\textcolor{arkblue}{ \href{https://arkevo.ai/blog/how-well-have-visual-agents-mastered-basic-action-abilities/}{Blog}}
}

\renewcommand{\headeright}{December 2026}
\renewcommand{\undertitle}{}
\renewcommand{\shorttitle}{Toy Challenge: How Well Have Visual Agents Mastered Basic Action Abilities?}

\begin{document}
\maketitle

\enlargethispage{0.50in}
\vspace{-6pt}
\noindent\begin{minipage}{\linewidth}
  \centering
  \includegraphics[width=\linewidth]{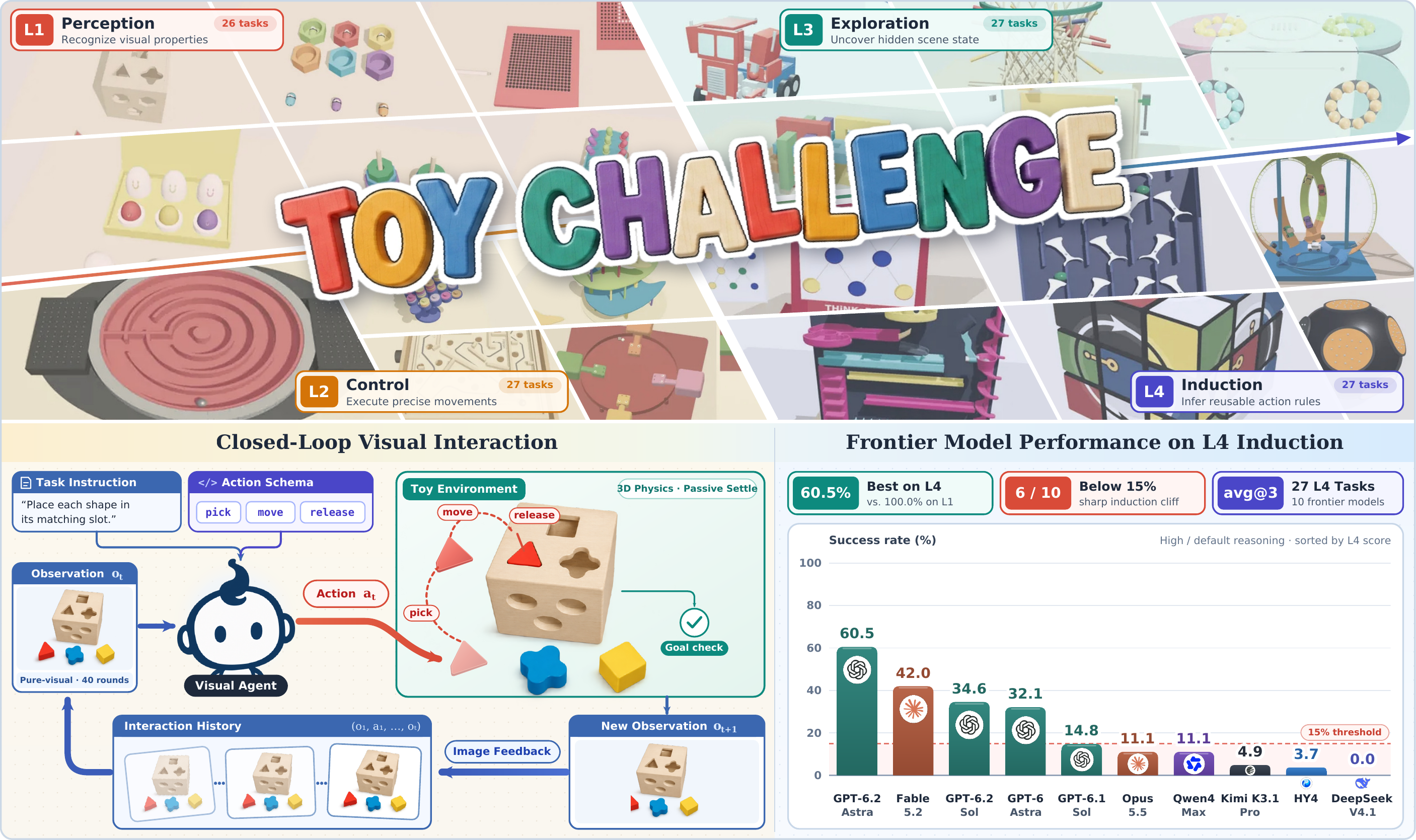}
  \captionsetup{hypcap=false}
  \captionof{figure}{\textbf{Overview of Toy Challenge.} \textbf{Top:} 107 interactive real-toy tasks across L1--L4 basic action abilities. \textbf{Bottom left:} Closed-loop pure-visual interaction. \textbf{Bottom right:} Frontier model performance on L4 Induction (\texttt{avg@3}).}
  \label{fig:overview}
\end{minipage}

\vspace{2pt}
\begin{abstract}
Frontier AI agents now excel in competition math, coding, and static visual reasoning. However, on the simplest physical interactions humans master in early childhood, they still struggle dramatically. Existing benchmarks either test passive perception without manipulation or entangle basic actions with domain knowledge, long-horizon planning, and robot embodiments, \textbf{leaving basic action abilities largely undiagnosed}. Grounded in early-childhood play, we separate \textbf{Information Use}---recognizing visible properties (\textbf{L1: Perception}) and executing precise movements (\textbf{L2: Control})---from \textbf{Information Acquisition}---uncovering hidden states (\textbf{L3: Exploration}) and inferring reusable rules from feedback (\textbf{L4: Induction}). We operationalize this taxonomy in \textbf{Toy Challenge}, \textbf{107 interactive tasks} derived from real children's toys under pure visual feedback with zero textual state or reward hints. Evaluating \textbf{10 frontier models across 22 reasoning configurations} initially looks strong on static cues, yet collapses once active discovery is required: even GPT-6.2 Astra drops from \textbf{100.0\% on L1 to 60.5\% on L4}, while \textbf{six of ten models score below 15\% on L4}. Moreover, scaling test-time reasoning \textbf{improves Information Use far more than Information Acquisition}, and solved L4 tasks remain fragile across identical repeats. Together, these results pinpoint \textbf{closing the perception--action loop} as the central bottleneck---frontier agents reason strongly over given scenes, yet still struggle to seek missing evidence, verify physical outcomes, and adapt reliably from feedback.
\end{abstract}

\newpage
\section{Introduction}
\label{sec:introduction}

Frontier agents now excel at competition math~\cite{shao2025deepseekmath}, coding~\cite{jimenez2024swe, luo2026gamecraft}, and static visual reasoning~\cite{babyvision}. However, on the simplest physical interactions humans begin mastering in early childhood through everyday play~\citep{piaget1952origins,gibson1988exploratory}, these same agents still fail at surprisingly high rates. Following developmental and ecological theories of action~\citep{gibson1979ecological,vonhofsten2004action,adolph2019motor}, we define \textbf{basic action abilities} as the foundational capacities for goal-directed physical interaction through closed-loop perceptual feedback---using visible cues to guide movement and manipulating objects to uncover and generalize regularities. Before pursuing general embodied agents, a fundamental question remains: \textit{How well have frontier visual agents actually mastered basic action abilities?}

\begin{wrapfigure}{r}{0.46\textwidth}
  \vspace{-10pt}
  \centering
  \includegraphics[width=\linewidth]{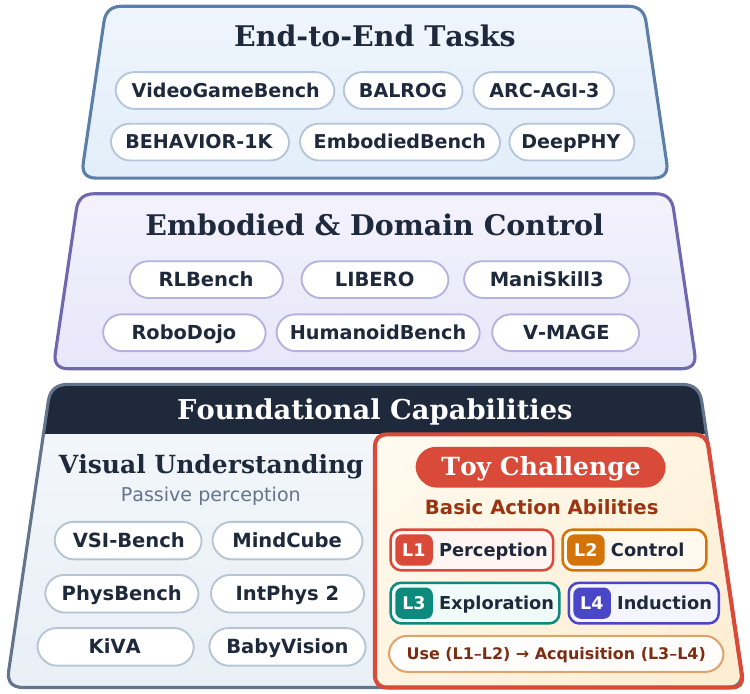}
  \vspace{-15pt}
  \caption{\textbf{Positioning by evaluation scope.} \textbf{Toy Challenge} isolates foundational \emph{basic action abilities} via closed-loop toy interaction.}
  \label{fig:positioning}
  \vspace{-10pt}
\end{wrapfigure}

\noindent\textbf{Why basic action remains undiagnosed.}
One might expect existing benchmarks to have surfaced this weakness. However, prior suites sit above or beside closed-loop basic action (\Cref{fig:positioning}): \emph{end-to-end task} suites~\citep{videogamebench,balrog,arcagi3,behavior1k,embodiedbench,deepphy} conflate action breakdowns with domain knowledge and long-horizon planning; \emph{embodied and domain-control} suites~\citep{rlbench,libero,maniskill3,robodojo,humanoidbench,vmage} couple manipulation to robot kinematics or game mechanics; and \emph{foundational} spatial, physical, and visual-analogy suites~\citep{vsibench,mindcube,physbench,intphys2,kiva,babyvision} test only \textbf{passive perception} where no action alters the scene. Without isolating manipulation from these confounders, \textbf{action-level failures remain largely invisible}.

\noindent\textbf{How we structure basic action.}
Developmental psychology shows that early physical competence matures across four stages~\citep{piaget1952origins,vonhofsten2004action,adolph2019motor,gibson1988exploratory,gopnik2004theory,schulz2007serious}. Crucially, this progression does not merely scale motor difficulty---it crosses one fundamental divide: \textbf{Information Use} versus \textbf{Information Acquisition}. Acting on visible cues (\emph{Information Use}) requires recognizing properties and contact relations (\textbf{L1: Perception}) and regulating position, orientation, force, and timing via feedback (\textbf{L2: Control}). Yet once decisive cues are hidden, agents must actively obtain them (\emph{Information Acquisition}): probing or shifting viewpoints to reveal hidden states (\textbf{L3: Exploration}), and inferring reusable action--effect rules from feedback (\textbf{L4: Induction}).

\noindent\textbf{How we instantiate it: Toy Challenge.}
Unlike complex games or robotic tasks, \textbf{real children's toys} naturally strip away textual manuals, domain priors, and long-horizon strategies while enforcing real 3D geometry and physical feedback. We operationalize our taxonomy in \textbf{Toy Challenge}, \textbf{107 interactive tasks} derived from real toys (\Cref{fig:overview}: 26 L1, 27 L2, 27 L3, 27 L4). Each task isolates a local episode under a strict \textbf{pure-visual protocol}---returning only an image and four minimal counters with \textbf{zero textual state or reward feedback}---across a 40-round budget, turn-based and continuous physics, and five-stage verification.

\noindent\textbf{What frontier agents reveal.}
Evaluating \textbf{10 frontier visual models across 22 reasoning configurations} initially looks strong: GPT-6.2 Astra saturates L1 Perception at \textbf{100.0\%}. However, performance collapses once agents must acquire information through interaction---GPT-6.2 Astra drops to \textbf{60.5\% on L4 Induction}, while \textbf{six of ten models score below 15\%}. One might expect larger reasoning budgets to close this gap; yet higher effort \textbf{improves Information Use far more than Information Acquisition}. Worse still, \textbf{solved L4 tasks remain fragile across identical repeats}, and local perception errors propagate directly into waiting or failure. Together, these findings pinpoint one central bottleneck---\textbf{closing the perception--action loop}: agents reason strongly over given scenes, yet still struggle to seek missing evidence, verify physical completion, and adapt reliably from feedback.

\noindent\textbf{Contributions.} Our work makes three primary contributions:
\begin{itemize}[itemsep=2pt,parsep=0pt,topsep=2pt]
  \item \textbf{Taxonomy.} A developmentally grounded four-level framework separating \emph{Information Use} (Perception and Control) from \emph{Information Acquisition} (Exploration and Induction).
  \item \textbf{Benchmark.} \textbf{Toy Challenge}, 107 verified real-toy tasks under a pure-visual closed-loop interaction protocol spanning turn-based and continuous physics.
  \item \textbf{Empirical Analysis.} Evaluation of 10 frontier models across 22 configurations, revealing the use--acquisition divide, asymmetric reasoning scaling, fragile L4 mastery, and perception-to-action error propagation.
\end{itemize}

\section{Related Work}
\label{sec:related_work}

Following our three-tier positioning in \Cref{fig:positioning}, we organize prior interactive and visual benchmarks by their primary evaluation scope and clarify how Toy Challenge complements each tier.

\paragraph{End-to-End Interactive Task Benchmarks}
A prominent body of work evaluates multimodal agents on complete interactive tasks across video games, world simulators, physical puzzles, and household workflows. In game and simulator environments, VideoGameBench~\citep{videogamebench} and BALROG~\citep{balrog} measure end-to-end progression across rich virtual worlds, while GameDojo~\citep{gamedojo} probes real-time game interaction under latency and timing constraints. A complementary thread targets open-ended rule discovery in interactive worlds, including ARC-AGI-3~\citep{arcagi3} and AutumnBench~\citep{autumnbench}.
In physical domains, PHYRE~\citep{bakhtin2019phyre} and I-PHYRE~\citep{li2024iphyre} evaluate physical problem solving through simulated interventions, while DeepPHY~\citep{deepphy} and CHAIN~\citep{chain} extend interactive physical reasoning to multimodal agents.
BEHAVIOR-1K~\citep{behavior1k}, RoboCasa~\citep{robocasa}, and EmbodiedBench~\citep{embodiedbench} further benchmark household and manipulation tasks across multiple abstraction levels.
While these benchmarks capture diverse forms of interactive competence, their evaluation primarily centers on solving tasks or learning environment dynamics, leaving the underlying action abilities less systematically differentiated.
Toy Challenge instead organizes evaluation around four fundamental action abilities---perception, control, exploration, and induction---and isolates their distinct information requirements through short-horizon interactions with diverse real-toy mechanisms.

\paragraph{Embodied and Domain-Specific Control Benchmarks}
A middle layer of interactive benchmarks evaluates manipulation and control skills bound to specific robotic embodiments or game domains. Across robot learning, single-arm manipulation suites such as Meta-World~\citep{metaworld}, RLBench~\citep{rlbench}, CALVIN~\citep{calvin}, LIBERO~\citep{libero}, and ManiSkill3~\citep{maniskill3} standardize contact-rich manipulation, language-conditioned control, and lifelong transfer, while RoboTwin~2.0~\citep{robotwin2} and RoboDojo~\citep{robodojo} expand bimanual and unified sim-and-real evaluation for generalist policies. Recent benchmarks further extend this axis toward high-DoF whole-body control (HumanoidBench~\citep{humanoidbench}), large-scale cross-embodiment agentic robotics (RobotWorld~\citep{robotworld}, Embodied First Exam~\citep{efe}), and time-aware robotic execution (RoboClock~\citep{roboclock}), alongside VLM-oriented diagnostic suites such as NativeEmbodied~\citep{nativeembodied}, IMBench~\citep{imbench}, and V-MAGE~\citep{vmage}. While indispensable for robot policy and domain-skill evaluation, success in this tier remains tightly coupled to multi-DoF arm kinematics, gripper dynamics, privileged simulator interfaces, or genre-specific mechanics. By drawing from real children's toys spanning heterogeneous mechanisms (fitting, stacking, balancing, gearing, latching, timing, and combinatorial switching), Toy Challenge defines embodiment-free capability levels by general \emph{information demands} rather than a single morphology or game genre.

\paragraph{Foundational Visual Understanding Benchmarks}
A third research thread isolates core perceptual and cognitive competencies inspired by spatial cognition, intuitive physics, and human development~\citep{lake2017building}. OpenEQA~\citep{openeqa} probes open-vocabulary embodied question answering, VSI-Bench~\citep{vsibench} and MindCube~\citep{mindcube} test visuospatial memory and multi-view mental modeling, PhysBench~\citep{physbench} and IntPhys~2~\citep{intphys2} evaluate intuitive physical reasoning across synthetic and real scenes, and KiVA~\citep{kiva} and BabyVision~\citep{babyvision} draw directly from developmental psychology to test visual analogies and non-verbal reasoning. These studies reveal persistent perceptual gaps in frontier vision--language models, yet operate predominantly in a \emph{passive} question-answering paradigm where the model inspects fixed images or videos without intervening on the world. In contrast, human developmental competence relies on \emph{active perception} and sensorimotor contingency~\citep{gibson1988exploratory,bajcsy1988active,schulz2007serious}---choosing actions that reveal occluded structure, verifying physical outcomes after manipulation, and revising beliefs from causal feedback. Toy Challenge bridges this divide by bringing developmentally grounded, low-knowledge foundational evaluation into a pure-visual closed-loop interactive regime.

\section{How Do Humans Develop Basic Action Abilities?}
\label{sec:taxonomy}

Humans acquire basic physical competence across four progressive stages in early childhood---moving from recognizing visible object properties and regulating movements, to actively exploring hidden structure and inferring causal rules through play.

\subsection{Four Stages of Early-Childhood Action Development}
\label{sec:dev_foundations}

\begin{figure}[!htbp]
  \centering
  \includegraphics[width=\linewidth]{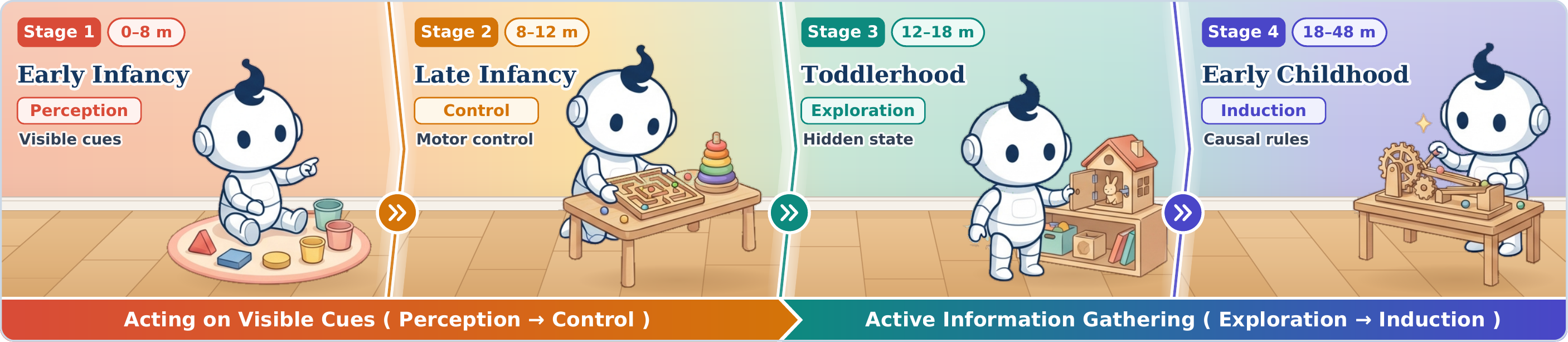}
  \caption{\textbf{Four developmental stages of basic action abilities in early childhood.} Through toy play, children progress from recognizing visible cues and regulating motor control (Stages~1--2) to actively exploring hidden states and inferring causal rules (Stages~3--4).}
  \label{fig:dev_stages}
\end{figure}

In classic developmental psychology~\citep{piaget1952origins,gibson1988exploratory}, early physical interaction matures across four recognizable stages (\Cref{fig:dev_stages}). During \textbf{early infancy (0--8\,m)}, infants shift attention to external objects and learn to distinguish shapes, colors, sizes, and contact states in view~\citep{piaget1952origins,gibson1988exploratory}. In \textbf{late infancy (8--12\,m)}, hand--eye coordination matures into goal-directed motor control, regulating reach, orientation, force, and timing via visual feedback~\citep{piaget1952origins,vonhofsten2004action,adolph2019motor}. In \textbf{toddlerhood (12--18\,m)}, solid object permanence drives active exploration---rotating toys, lifting covers, and probing parts to uncover hidden states~\citep{piaget1952origins,gibson1988exploratory}. Finally, in \textbf{early childhood (18--48\,m)}, young children act as ``little scientists,'' systematically varying actions across attempts to infer how unfamiliar toys work and generalize causal rules~\citep{gopnik2004theory,schulz2007serious}. Grounded in this progression, we define \textbf{basic action abilities} as the perception-guided capacities for using visible cues to direct physical movement and actively manipulating objects to uncover hidden states and infer reusable action--effect rules.

\subsection{A Four-Level Taxonomy of Basic Action Abilities}
\label{sec:four_levels}

Mirroring these four developmental stages, we organize basic action abilities along a single axis---\textbf{Information Use} (L1--L2) versus \textbf{Information Acquisition} (L3--L4). Each level adds a distinct informational requirement over the previous one.

\paragraph{L1: Perception (\emph{Information Use})}
Recognize action-relevant object attributes, spatial relations, orientations, contact states, or motion cues directly from available observations. Motor execution stays minimal so that altering a decisive visual relation directly changes the required action choice.

\paragraph{L2: Control (\emph{Information Use})}
Builds on L1 by shifting the difficulty from recognizing visible cues to executing precise physical movement: given public goals and visible controls, the agent must continuously regulate position, orientation, force, trajectory, and timing through visual feedback until objects physically settle.

\paragraph{L3: Exploration (\emph{Information Acquisition})}
Crosses from acting on visible information to actively acquiring it. Unlike L1 and L2, decisive scene states or obstructions are hidden from the initial view; the agent must purposefully shift viewpoints or probe objects to uncover \emph{what the hidden state is}, and use that revealed evidence to redirect subsequent manipulation (blind camera sweeps or exhaustive clicking do not qualify).

\paragraph{L4: Induction (\emph{Information Acquisition})}
Advances beyond L3's discovery of a single hidden state---and beyond L2's feedback correction under known controls---to discovering \emph{how the environment transforms under actions}. Treating interactive trials as interventions, the agent must infer an initially unstated, reusable action--effect rule from multiple observations, generalize it to novel states or untested controls, and revise hypotheses when contradicted by feedback.

\section{The Toy Challenge Benchmark}
\label{sec:benchmark}

Grounded in the four-level taxonomy of \Cref{sec:taxonomy}, we introduce \textbf{Toy Challenge}, a benchmark of \textbf{107 interactive tasks} derived from real children's toys and physical puzzles. Real toys provide an ideal testbed for basic action abilities: each prototype embodies a focused, self-contained physical mechanism (fitting, stacking, balancing, gearing, latching, timing, or combinatorial switching) with local goals, minimal domain lore, and clear visual affordances. The suite is balanced across all four levels---26 for L1 Perception, 27 for L2 Control, 27 for L3 Exploration, and 27 for L4 Induction (\Cref{tab:benchmark_stats}). Manufacturer age recommendations document prototype provenance only and are never treated as human developmental passing ages.

\subsection{Task Definition}
\label{sec:task_def}

Each Toy Challenge task is instantiated as a self-contained interactive package $\tau = (d, \cE, \cA, g)$ built around a single real-world toy mechanism (\Cref{fig:overview}, bottom left). Visually, a task presents a focused tabletop virtual toy scene---such as a shape-sorting cube, a tilting marble labyrinth, a latched wooden cabinet, or a geared mechanical puzzle---with clean geometry, local physical goals, and immediate visual affordances rather than sprawling open worlds or domain lore.

\noindent\textbf{What a task package contains.}
Every task follows a unified specification with four coordinated components: task metadata recording the target capability level, source toy provenance, clock regime, and budget settings; a concise natural-language instruction $d$ stating the public goal, available controls, and completion criteria (accompanied by a public goal reference image when visually helpful); a deterministic seeded virtual environment $\cE$ paired with its toy-native structured action schema $\cA$ and programmatic evaluator $g$ checking final physical configuration, process constraints, and post-release stability; and a schema-compliant reference oracle together with automated verification tests used to validate every release.

\noindent\textbf{What the agent observes and does.}
At episode initialization, the agent receives the system protocol, task instruction $d$, and action schema $\cA$ exactly once. Interaction then unfolds as a closed perception--action loop: at each round $t$, the agent observes an image $o_t$ of the current scene and generates structured action command(s) conditioned on its visual interaction history,
\begin{equation}
  \label{eq:policy}
  a_t \sim \pi\!\left(\cdot \;\middle|\; d, \cA, o_0, a_0, \dots, o_t\right).
\end{equation}
Rather than operating low-level robot joint torques, the agent manipulates the toy directly through its natural affordances---picking and placing parts, tilting knobs, rotating viewpoints, probing latches, pressing switches, waiting for motion to settle, or resetting the scene. Each command alters the virtual toy environment and produces updated visual feedback $o_{t+1}$, requiring the agent to confirm physical progress from pixels alone until $g$ triggers completion or the interaction budget expires.

\subsection{Interaction Protocol}
\label{sec:protocol}

To ensure that performance reflects basic action ability rather than text shortcuts or runtime artifacts, every trial executes inside a unified closed-loop harness governing observation, progression, and termination.

\noindent\textbf{Observation and feedback.}
On every turn, the environment returns strictly one image $o_t$ alongside four minimal counters (attempt index, current step, step budget, and remaining steps). No textual toy state, coordinates, collision logs, action-acceptance flags, progress scores, or failure diagnostics are ever exposed. Agents may optionally include a short self-memory note in their reply, ensuring that all information about the toy must be read directly from the image.

\noindent\textbf{Time, budget, and resets.}
Each trial shares a fixed budget of \textbf{40 interaction rounds}, advancing under one of two clock regimes dictated by toy mechanics. In \textbf{action-clock} tasks (88 tasks), the environment executes 1--3 sequential commands per round before returning the next image; in \textbf{fixed-clock} tasks (19 tasks), it accepts one command (or a no-op step) and advances simulation time by $\Delta t = 0.25$\,s while gravity, motors, and momentum evolve. Simulation always pauses during model inference and network transit so latency never confounds physical timing. Within this shared budget, invoking a reset restores the identical seeded initial scene (clearing any held object) while retaining conversation history---enabling recovery from errors or controlled experimentation on L4 tasks---while malformed replies still consume one round without executing an action.

\noindent\textbf{Termination and auditability.}
A trial ends immediately once the programmatic evaluator $g$ certifies completion, or when the 40-round budget is exhausted. Because budgets constrain decisions rather than physical consequence, exhausting all rounds stops further commands while keeping active grips and controls in place and passively advancing physics in 0.25\,s increments (up to a task-declared ceiling, default 30\,s) until success, failure, or timeout. Every trial logs immutable turn-by-turn images, raw replies, parsed actions, private simulator snapshots, and continuous video for exact replay verification.

\subsection{Data Construction and Quality Assurance}
\label{sec:construction}

\begin{figure}[t]
  \centering
  \includegraphics[width=\linewidth]{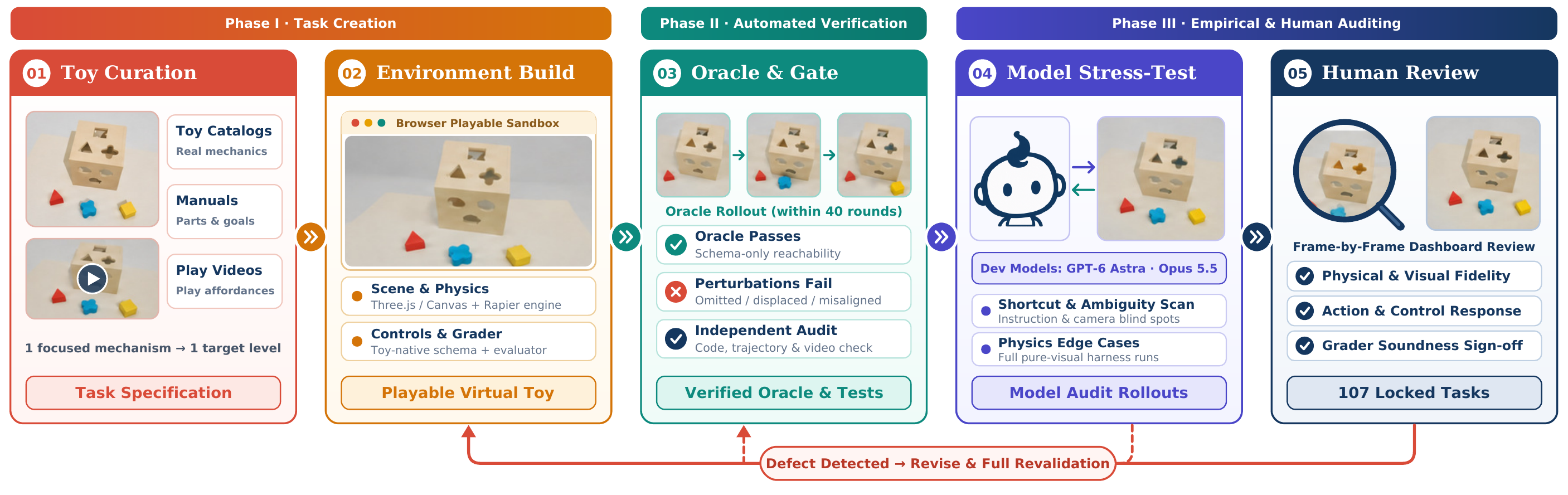}
  \caption{\textbf{Five-stage data construction and quality-assurance pipeline.} Every task progresses from documented toy prototypes through interactive implementation, oracle and negative-perturbation validation, development-stage model auditing, and manual Dashboard trajectory inspection with iterative revalidation.}
  \label{fig:pipeline}
\end{figure}

Building faithful interactive benchmarks at scale carries two persistent hazards: virtual environments whose physics or affordances diverge from real toys, and brittle graders that misclassify trajectories. We address both through a five-stage pipeline progressing from task creation to automated verification and empirical human auditing (\Cref{fig:pipeline}).

\noindent\textbf{Task creation.}
We first survey manufacturer catalogs, manuals, and play demonstrations to document each toy's physical components, kinematics, and natural goals, isolating a focused short-horizon interaction tailored to a single target capability level. Coding agents then implement each task within our unified package template using Three.js or HTML5 Canvas alongside Rapier rigid-body physics where required, producing a browser-playable environment suitable for direct human playtesting.

\noindent\textbf{Automated verification.}
Before any evaluated model sees a task, a developer agent authors a reference oracle policy strictly within the public action schema $\cA$, confirming reachability well within the 40-round budget. Automated checks enforce that the oracle passes while targeted negative perturbations---omitted steps, displaced placements, or invalid orientations---reliably fail, and an independent reviewer agent audits code, trajectories, and video for physical fidelity and grader soundness.

\noindent\textbf{Empirical and human auditing.}
Verified tasks then undergo stress testing with frontier development models (GPT-6 Astra High and Opus 5.5 High) to expose hidden shortcuts, ambiguous instructions, camera blind spots, and physics edge cases. Finally, human reviewers inspect each task frame by frame in an interactive Dashboard juxtaposing instructions, oracle videos, and model rollouts; any environment defect or scoring mismatch loops back into targeted revision and full revalidation before version lock. The resulting benchmark comprises 107 verified tasks balanced across all four levels and both clock regimes (\Cref{tab:benchmark_stats}).

\begin{table}[!htbp]
  \centering
  \caption{\textbf{Summary of Toy Challenge benchmark composition.} Tasks are balanced across all four levels and two information regimes. Clock modes follow toy mechanics: L1 and L3 are exclusively action-clock, while fixed-clock dynamics concentrate in L4 induction (17) and L2 continuous control (2).}
  \label{tab:benchmark_stats}
  \small
  \begin{tabular}{llcccc}
    \toprule
    \textbf{Information Regime} & \textbf{Capability Level} & \textbf{Tasks} & \textbf{Action Clock (1--3/rd)} & \textbf{Fixed Clock (0.25\,s)} & \textbf{Shared Budget} \\
    \midrule
    \multirow{2}{*}{Information Use}
      & L1: Perception   & 26 & 26 & 0  & 40 rounds \\
      & L2: Control      & 27 & 25 & 2  & 40 rounds \\
    \midrule
    \multirow{2}{*}{Information Acquisition}
      & L3: Exploration  & 27 & 27 & 0  & 40 rounds \\
      & L4: Induction    & 27 & 10 & 17 & 40 rounds \\
    \midrule
    \textbf{Total} & \textbf{All Four Levels} & \textbf{107} & \textbf{88 (82.2\%)} & \textbf{19 (17.8\%)} & \textbf{40 rounds} \\
    \bottomrule
  \end{tabular}
\end{table}

\section{Benchmarking Results}
\label{sec:experiments}

We evaluate frontier multimodal models on Toy Challenge to establish how well current visual agents master basic action abilities and how they spend tokens and interaction turns.

\subsection{Experimental Setup}
\label{sec:setup}

All experiments follow the pure-visual interaction protocol of \Cref{sec:protocol}, evaluating \textbf{10 frontier visual models across 22 reasoning configurations}.

\noindent\textbf{Models and reasoning configurations.}
We evaluate ten frontier models spanning six major
families: GPT-6.2 Astra and GPT-6.2 Sol
\cite{openai2026gpt62},
GPT-6 Astra \cite{openai2026gpt6astra},
GPT-6.1 Sol \cite{openai2026gpt61sol},
Claude Fable 5.2 \cite{anthropic2026fable52},
and Claude Opus 5.5 \cite{anthropic2026opus55}
across Low, Medium, and High reasoning effort,
alongside Qwen4-Max \cite{qwen2026qwen4max}
at Default effort and
Kimi K3.1 Pro \cite{moonshot2026kimik31pro},
HY4 \cite{tencent2026hy4},
and DeepSeek V4.1 \cite{deepseek2026v41flash}
at High effort.
Evaluating six models across all three effort tiers
enables controlled analysis of test-time reasoning
scaling across capability levels.

\noindent\textbf{Evaluation protocol and metrics.}
Each configuration runs three independent repeats on all 107 tasks under the shared 40-round budget and a 64K-token per-round output ceiling.
Our primary metric is \textbf{\texttt{avg@3}}, the success rate averaged over all three repeats per task and equally across all 107 tasks, complemented by median output tokens and interaction turns.

\subsection{Main Results}
\label{sec:main_results}

\begin{figure}[t]
  \centering
  \includegraphics[width=\linewidth]{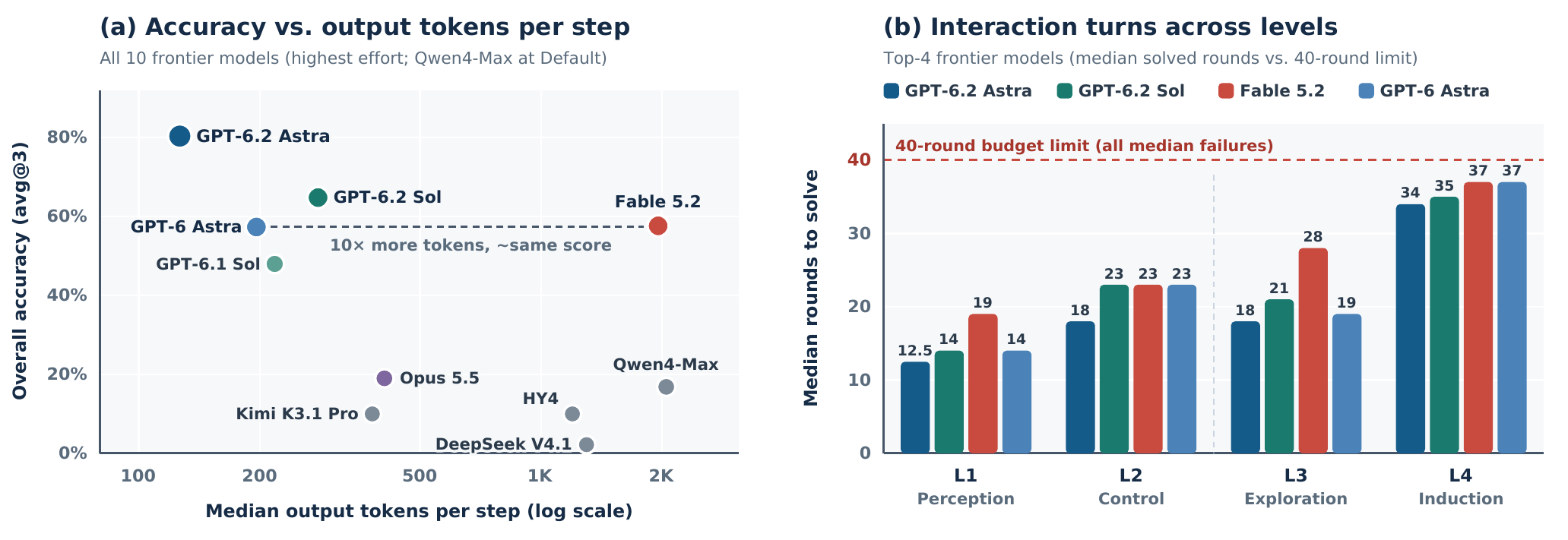}
  \caption{\textbf{Compute efficiency and interaction horizon across Toy Challenge.} \textbf{(a)} Overall accuracy (\texttt{avg@3}) versus median output tokens per step (log scale) across all 10 models: concise visual-action representations dominate the top-left frontier, whereas 10$\times$--16$\times$ longer outputs fail to purchase interactive competence. \textbf{(b)} Median turns to solve across L1--L4 for the top four models, climbing sharply from 12.5--19 rounds on L1 to 34--37 rounds on L4 against the 40-round budget ceiling (where all 10 models' median failures terminate).}
  \label{fig:tokens_turns}
\end{figure}

\Cref{tab:main_results} reports \texttt{avg@3} accuracy across all 22 configurations, while \Cref{fig:tokens_turns} maps the corresponding token and interaction-turn footprint across all ten models. Together, these results establish two central findings.

\begin{table}[t]
  \centering
  \caption{\textbf{Benchmarking results across 10 frontier models and 22 reasoning configurations on Toy Challenge.} All scores report \texttt{avg@3} (\%); Tokens / Step reports median output tokens per interaction step. Best score per column is in \textbf{bold}.}
  \label{tab:main_results}
  \footnotesize
  \setlength{\tabcolsep}{8.5pt}
  \begin{tabular}{@{}ll cccc >{\columncolor{arktint}}c c@{}}
    \toprule
    \textbf{Model} & \textbf{Effort} & \textbf{Overall} & \textbf{L1} & \textbf{L2} & \textbf{L3} & \textbf{L4} & \textbf{Tokens / Step} \\
    \midrule
    GPT-6.2 Astra  & High    & \textbf{80.4} & \textbf{100.0} & \textbf{85.2} & \textbf{76.5} & \textbf{60.5} & 126 \\
                   & Medium  & 76.0 & 98.7 & 84.0 & \textbf{76.5} & 45.7 & 77 \\
                   & Low     & 74.8 & 98.7 & 79.0 & 69.1 & 53.1 & 56 \\
    \midrule
    GPT-6.2 Sol    & High    & 64.8 & 94.9 & 69.1 & 61.7 & 34.6 & 279 \\
                   & Medium  & 62.6 & 98.7 & 69.1 & 58.0 & 25.9 & 176 \\
                   & Low     & 54.2 & 92.3 & 50.6 & 53.1 & 22.2 & 93 \\
    \midrule
    Fable 5.2      & High    & 57.6 & 84.6 & 54.3 & 50.6 & 42.0 & 1,955 \\
                   & Medium  & 33.0 & 48.7 & 32.1 & 30.9 & 21.0 & 452 \\
                   & Low     & 32.4 & 62.8 & 29.6 & 23.5 & 14.8 & 375 \\
    \midrule
    GPT-6 Astra    & High    & 57.3 & 94.9 & 55.6 & 48.1 & 32.1 & 196 \\
                   & Medium  & 54.8 & 88.5 & 59.3 & 51.9 & 21.0 & 107 \\
                   & Low     & 47.0 & 84.6 & 53.1 & 43.2 & 8.6  & 67 \\
    \midrule
    GPT-6.1 Sol    & High    & 48.0 & 82.1 & 50.6 & 45.7 & 14.8 & 218 \\
                   & Medium  & 39.9 & 76.9 & 37.0 & 35.8 & 11.1 & 118 \\
                   & Low     & 35.5 & 67.9 & 32.1 & 27.2 & 16.0 & 76 \\
    \midrule
    Opus 5.5       & High    & 19.0 & 28.2 & 14.8 & 22.2 & 11.1 & 408 \\
                   & Medium  & 10.9 & 15.4 & 11.1 & 14.8 & 2.5  & 257 \\
                   & Low     & 6.5  & 7.7  & 6.2  & 6.2  & 6.2  & 159 \\
    \midrule
    Qwen4-Max      & Default & 16.8 & 34.6 & 8.6  & 13.6 & 11.1 & 2,048 \\
    Kimi K3.1 Pro  & High    & 10.0 & 25.6 & 6.2  & 3.7  & 4.9  & 381 \\
    HY4            & High    & 10.0 & 25.6 & 4.9  & 6.2  & 3.7  & 1,197 \\
    DeepSeek V4.1  & High    & 2.2  & 5.1  & 1.2  & 2.5  & 0.0  & 1,298 \\
    \bottomrule
  \end{tabular}
\end{table}

\noindent\textbf{Frontier tier gap and token inefficiency.}
Even on short-horizon toy interactions with clear visual affordances, strong competence concentrates in a narrow top tier, as shown in \Cref{tab:main_results}. \textbf{GPT-6.2 Astra} leads by a wide margin at \textbf{80.4\%} overall and \textbf{60.5\%} on L4 Induction, followed by \textbf{GPT-6.2 Sol}, \textbf{Fable 5.2}, and \textbf{GPT-6 Astra} between 57.3\% and 64.8\% overall. Below this leading quartet, competence drops abruptly: \textbf{GPT-6.1 Sol} falls to 14.8\% on L4, and the remaining five models score between 2.2\% and 19.0\% overall, leaving \textbf{six of ten models below 15\% on L4} and five tasks universally unsolved across all configurations. Crucially, \Cref{fig:tokens_turns}a rules out insufficient deliberation as the bottleneck. GPT-6.2 Astra leads while emitting just \textbf{126 tokens per step}, whereas Fable 5.2 emits roughly \textbf{10$\times$ more tokens per step} than GPT-6 Astra for a nearly identical overall score, and lower-scoring models such as Qwen4-Max, HY4, and DeepSeek V4.1 exceed 1,100 tokens per step without grounding in the toy geometry.

\vspace{-1mm}
\begin{findings}
\textbf{Most frontier models still struggle with basic action abilities.} Static math or coding gains do not transfer to short-horizon physical interaction, and longer chains cannot substitute for grounded action.
\end{findings}

\noindent\textbf{Information use versus information acquisition.}
Breaking accuracy down by capability level exposes a universal structural divide in \Cref{tab:main_results}. Across all ten models, performance peaks when decisive cues are already visible at L1 and degrades steadily as tasks require precise physical control at L2, active exploration of hidden states at L3, or causal rule induction at L4. Even GPT-6.2 Astra drops 39.5 percentage points from saturating L1 Perception at 100.0\% down to 60.5\% on L4 Induction, while the same L1-to-L4 cliff exceeds 60 percentage points for GPT-6.2 Sol, GPT-6 Astra, and GPT-6.1 Sol. Interaction horizons mirror this exact divide in \Cref{fig:tokens_turns}b: leading models solve L1 tasks cleanly in 12.5 to 19 rounds, require more turns across L2 and L3, and press directly against the 40-round budget ceiling on L4 at 34 to 37 rounds, while failed episodes across every model exhaust all 40 rounds without converging.

\begin{findings}
\textbf{Models use information better than they discover it.} Near-saturated static perception masks a steep bottleneck in active exploration and rule induction---the primary frontier for next-generation agents.
\end{findings}

\section{In-Depth Analysis}
\label{sec:analysis}

\Cref{sec:main_results} shows \emph{where} frontier models fall short; we now dig deeper in three linked questions---whether more thinking closes the gap (\Cref{sec:analysis_scaling}), whether solved tasks are truly mastered (\Cref{sec:analysis_reliability}), and where the perception--action loop breaks (\Cref{sec:analysis_failure}).

\subsection{Can More Thinking Close the Gap?}
\label{sec:analysis_scaling}

\begin{figure}[t]
  \centering
  \includegraphics[width=\linewidth]{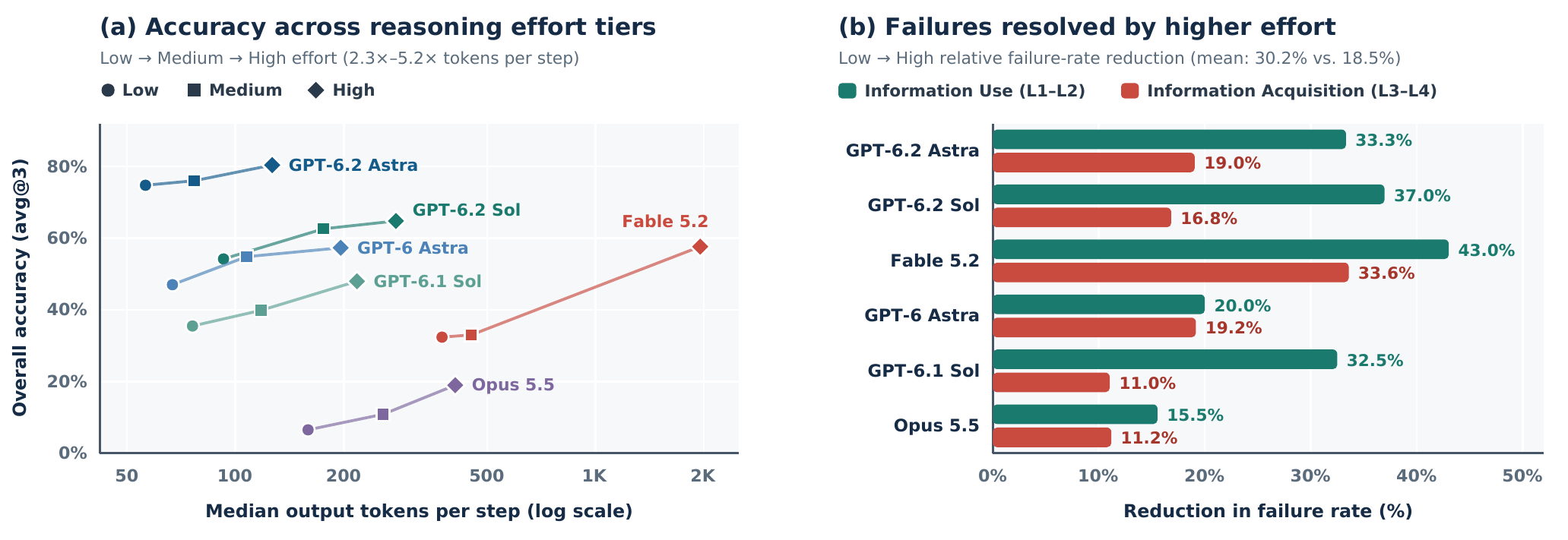}
  \caption{\textbf{Test-time reasoning scaling across all six multi-effort models.} \textbf{(a)} Overall \texttt{avg@3} versus median output tokens per step (log scale) across Low, Medium, and High effort. \textbf{(b)} Relative failure-rate reduction ($\mathrm{FRR}$, \Cref{eq:frr}) from Low to High effort comparing Information Use (L1--L2) against Information Acquisition (L3--L4).}
  \label{fig:scaling}
\end{figure}

To test whether interactive exploration and induction simply require larger test-time thinking budgets, we compare Low, Medium, and High reasoning effort across all six multi-effort models in \Cref{fig:scaling}. Because baseline accuracy differs between \emph{Information Use} across L1--L2 and \emph{Information Acquisition} across L3--L4, we measure relative failure-rate reduction from Low to High effort:
\begin{equation}
  \label{eq:frr}
  \mathrm{FRR}_{\mathrm{Low}\to\mathrm{High}} = \frac{\mathrm{Acc}_{\mathrm{High}} - \mathrm{Acc}_{\mathrm{Low}}}{100 - \mathrm{Acc}_{\mathrm{Low}}} \times 100\%.
\end{equation}

\noindent\textbf{More thinking helps every model, but scales Use far better than Acquisition.}
Increasing reasoning effort from Low to High raises overall accuracy across all six models by \textbf{5.6 to 25.2\,pp} while multiplying output length by \textbf{2.3$\times$ to 5.2$\times$} per step in \Cref{fig:scaling}a. Yet decomposing these gains in \Cref{fig:scaling}b exposes a universal asymmetry across all six models: higher effort resolves a much larger share of remaining failures in \emph{Information Use} than in \emph{Information Acquisition}, averaging \textbf{30.2\% versus 18.5\%} relative failure-rate reduction, with GPT-6.2 Astra at 33.3\% versus 19.0\% and GPT-6.2 Sol at 37.0\% versus 16.8\% (\Cref{fig:effort_flows}). Extra deliberation sharpens reasoning over visible cues, yet struggles to unlock active exploration and causal rule induction.

\begin{findings}
\textbf{Reasoning scales information use better than information acquisition.} Extra test-time thinking sharply improves acting on visible cues, yet yields far weaker gains for active exploration and rule induction.
\end{findings}

\subsection{Are Solved Tasks Truly Mastered?}
\label{sec:analysis_reliability}

\begin{figure}[t]
  \centering
  \includegraphics[width=\linewidth]{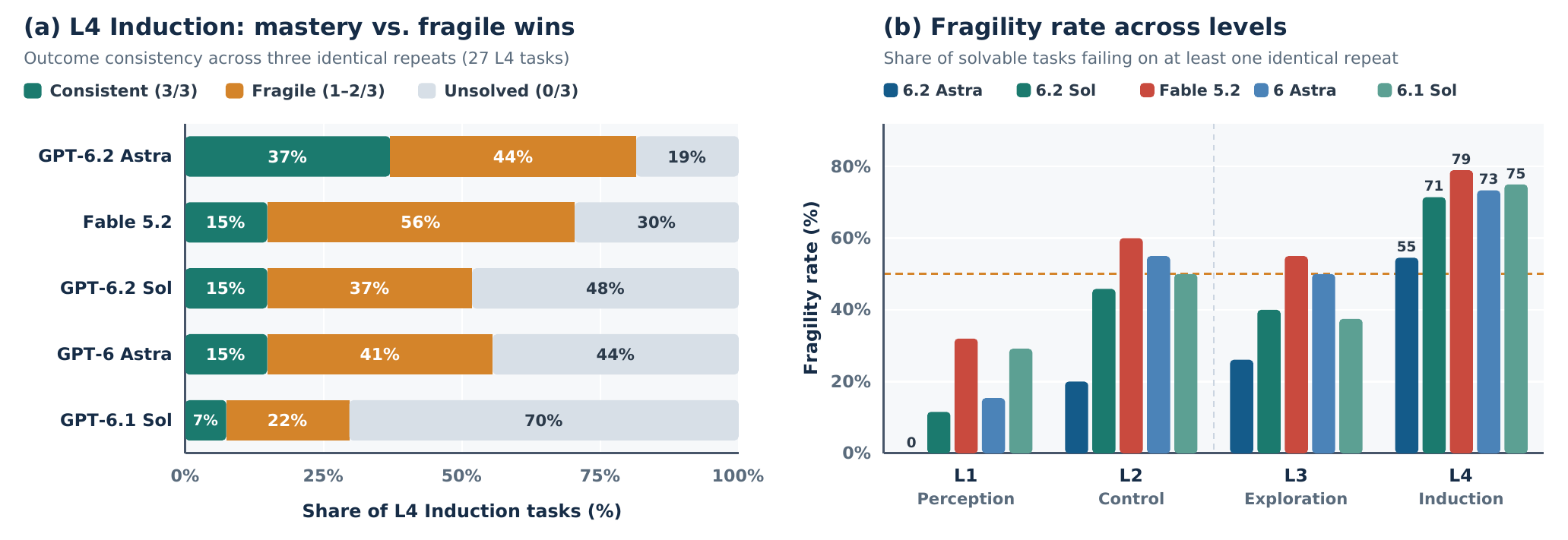}
  \caption{\textbf{Execution reliability versus fragility across L1--L4 for the top five models} (High effort). \textbf{(a)} Breakdown of all 27 L4 Induction tasks into consistently solved (3/3), fragile (1--2/3), and unsolved (0/3). \textbf{(b)} Fragility rate (share of solvable tasks failing on at least one repeat) climbing sharply from L1 to L4.}
  \label{fig:reliability}
\end{figure}

Even when High-effort frontier models succeed on an interactive task, average accuracy alone cannot tell whether the model has genuinely mastered the skill or stumbled into a lucky trajectory. Across the three identical repeats of each task, we classify outcomes as \emph{consistently solved} when all repeats pass, \emph{fragile} when only one or two pass, or \emph{unsolved} when none pass, and measure the \emph{fragility rate}---the share of solvable tasks that fail on at least one identical repeat---for the top five models in \Cref{fig:reliability}.

\noindent\textbf{Consistent mastery collapses on L4 into fragile trial-and-error.}
Across all five leading models, execution reliability drops sharply from L1 to L4 in \Cref{fig:reliability}. On L1 Perception, GPT-6.2 Astra achieves \textbf{100\% consistent mastery} across all 26 tasks and GPT-6.2 Sol reaches 88.5\%. On L4 Induction, however, consistent mastery collapses to just \textbf{37.0\%} on GPT-6.2 Astra and \textbf{7.4\% to 14.8\%} on Fable 5.2, GPT-6.2 Sol, GPT-6 Astra, and GPT-6.1 Sol. Put differently, \textbf{55\% to 79\% of the L4 tasks these models can solve fail to repeat reliably} across identical trials, and raising reasoning effort from Low to High still leaves 40\% to 67\% of solvable L3--L4 tasks fragile.

\begin{findings}
\textbf{Interactive successes remain fragile rather than mastered.} Even when models solve rule-induction tasks, most wins fail to repeat reliably across identical trials, reflecting brittle trial-and-error.
\end{findings}

\subsection{Where Does the Perception--Action Loop Break?}
\label{sec:analysis_failure}

\begin{figure}[t]
  \centering
  \includegraphics[width=\linewidth]{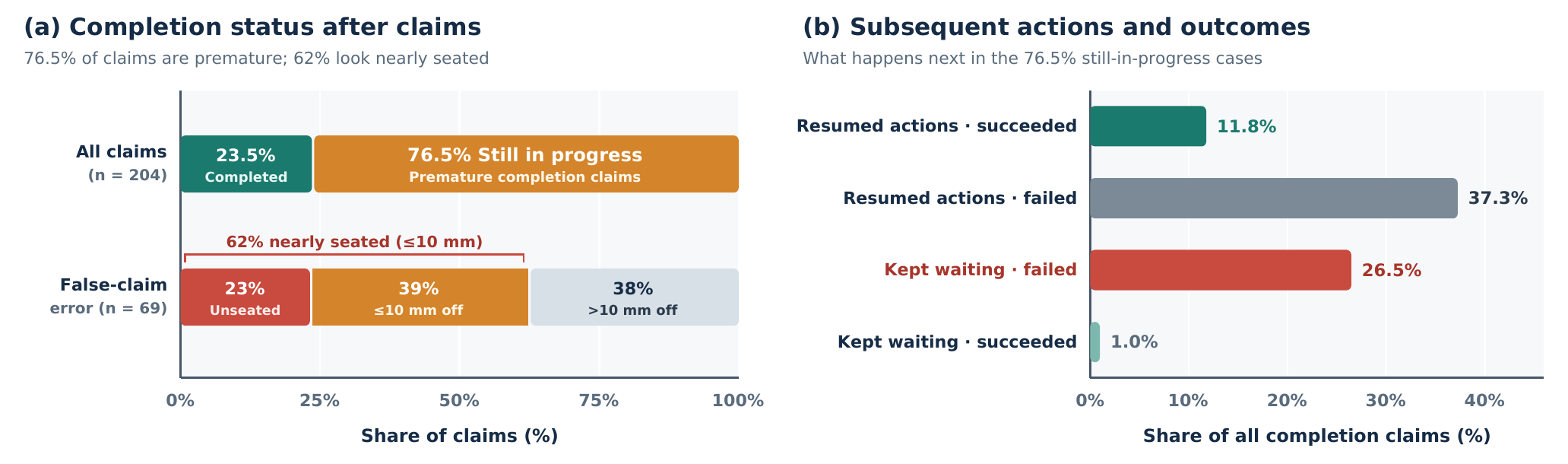}
  \caption{\textbf{Outcomes after models declare task completion across all 10 models ($n = 204$).} \textbf{(a)} Actual task status within two further steps (top) and ground-truth geometry of audited false claims (bottom; 62\% within $\le$10\,mm or unseated). \textbf{(b)} Subsequent actions and final outcomes for the 76.5\% still-in-progress cases (shares of all 204 claims).}
  \label{fig:failure_anatomy}
\end{figure}

During interaction, perception is not only needed to interpret the initial scene---it must verify whether each action actually succeeded, whether parts are seated stably, and what still needs correction. Across all ten models, we trace all 204 trajectories where a model declares that ``the task is complete'' and record both actual completion within two further steps and the model's subsequent actions in \Cref{fig:failure_anatomy}, complemented by ground-truth geometry checks on audited false claims and full failure-mode accounting.

\noindent\textbf{Misjudged completion propagates directly into waiting and failure.}
Across all failed trials with full telemetry, interface crashes are negligible---only \textbf{0.7\%} stem from action formatting errors and 13.0\% from environment failures---while \textbf{86.3\%} slowly exhaust the 40-round budget. Tracing completion claims in \Cref{fig:failure_anatomy} shows how local perception errors drive this attrition (\Cref{app:claims}): only \textbf{23.5\%} of claims actually finish within two steps, whereas \textbf{76.5\%} occur while the task is still incomplete. Ground-truth geometry checks further reveal that \textbf{62\%} of audited false claims look nearly finished, either aligned yet unseated or off by at most 10\,mm. Once misjudged, the error propagates directly into action: \textbf{26.5\%} stop manipulating, keep waiting until round 40, and fail; \textbf{37.3\%} resume acting yet still fail, often disturbing earlier placements; and only \textbf{11.8\%} recover to succeed. Step-by-step visual trajectories illustrating these mechanisms across L1--L4 appear in \Cref{app:cases}.

\begin{findings}
\textbf{Perception errors propagate directly into action.} Models routinely mistake near-aligned states for finished goals, halting into passive waiting or failing to recover rather than correcting local physical mismatches.
\end{findings}

\FloatBarrier

\section{Conclusion}
\label{sec:conclusion}

In this paper, we asked whether frontier visual agents have mastered the basic action abilities that humans begin acquiring in early childhood. To diagnose these abilities without confounding them with domain knowledge, long-horizon planning, or robot-specific embodiments, we introduced a developmentally grounded taxonomy separating \emph{Information Use} (Perception and Control) from \emph{Information Acquisition} (Exploration and Induction), and operationalized it in \textbf{Toy Challenge}, a pure-visual benchmark of 107 interactive real-toy tasks. Across frontier models, our evaluation reveals a consistent structural divide: agents act effectively on visible cues, yet struggle steeply when they must actively uncover hidden states or induce reusable action--effect rules. Our analyses show that scaling test-time reasoning primarily improves acting on available information rather than acquiring new information, that interactive successes remain fragile rather than reliably mastered, and that local perception errors propagate directly into subsequent action. Bridging passive visual intelligence and genuine physical agency will require closing the perception--action loop---building agents that do not merely think longer over static images, but actively explore, verify physical outcomes, and learn reusable causal rules through interaction.

\bibliographystyle{unsrtnat}
\bibliography{references}

\newpage
\appendix
\renewcommand{\thefigure}{A\arabic{figure}}
\setcounter{figure}{0}
\renewcommand{\thetable}{A\arabic{table}}
\setcounter{table}{0}
\section{Extended Analysis and Additional Results}
\label{app:extended}

\subsection{Task-Level Transitions Across Reasoning Effort Tiers}
\label{app:flows}

\begin{figure}[!htbp]
  \centering
  \includegraphics[width=0.98\linewidth]{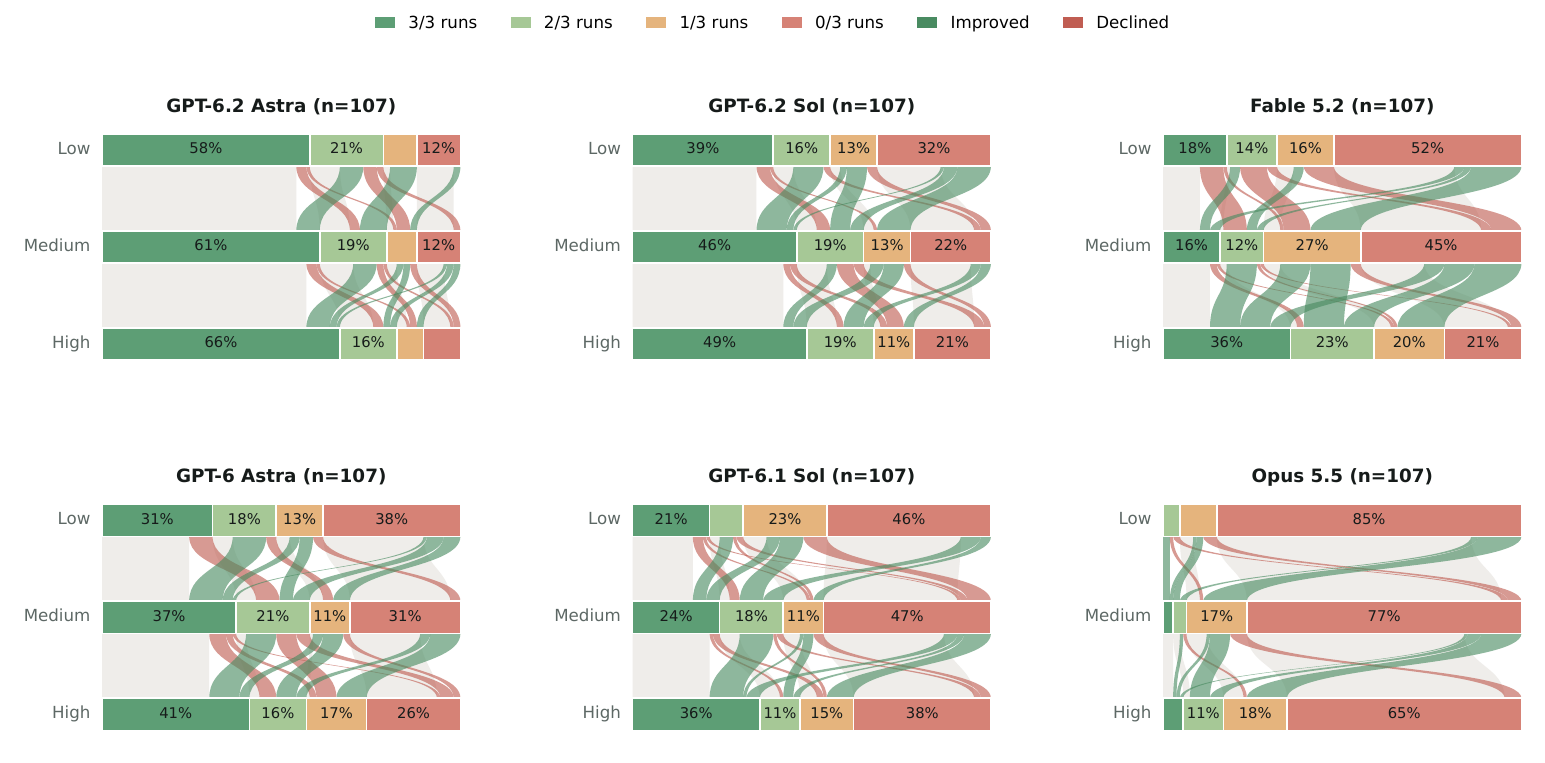}
  \caption{\textbf{Task-level performance flows across reasoning effort tiers (Low $\rightarrow$ Medium $\rightarrow$ High).} Stacked bars show the share of all 107 tasks achieving 3/3, 2/3, 1/3, or 0/3 successful runs at each setting; ribbons track tasks improving (green), remaining unchanged (gray), or declining (red) between adjacent effort tiers.}
  \label{fig:effort_flows}
\end{figure}

\Cref{fig:effort_flows} visualizes task-level consistency transitions across Low, Medium, and High reasoning effort for all six multi-effort models across all 107 tasks ($n = 107$). While moving from Low to High consistently increases the share of reliably solved tasks (3/3 runs)---for instance, from 58\% to 66\% for GPT-6.2 Astra and from 18\% to 36\% for Fable 5.2---non-trivial downward ribbons (red) persist in every model, underscoring the stochastic fragility of multi-step interactive trajectories even at High reasoning effort.

\subsection{Per-Model Breakdown of Completion Claims}
\label{app:claims}

\Cref{tab:app_claims} details all 204 first whole-task completion claims identified across the 10 evaluated models alongside each model's optional \texttt{note} coverage rate. Because note coverage spans from 10\%--21\% in GPT models to 62\%--99\% in Fable, Opus, Qwen, HY4, Kimi, and DeepSeek, raw claim counts serve strictly as lower bounds and should not be compared across families without conditioning on note usage.

\begin{table}[!htbp]
  \centering
  \caption{\textbf{First whole-task completion claims and subsequent outcomes across all 10 models ($n = 204$).} \emph{Confirmed} denotes environment success within $\le$2 steps of the claim. Note coverage reports the fraction of steps containing a non-empty \texttt{note} field.}
  \label{tab:app_claims}
  \footnotesize
  \setlength{\tabcolsep}{5.0pt}
  \begin{tabular}{lccccccc}
    \toprule
    \textbf{Model} & \textbf{Note Cov.} & \textbf{Total} & \textbf{Confirmed} & \textbf{Resume $\to$ S} & \textbf{Resume $\to$ F} & \textbf{Wait $\to$ F} & \textbf{Wait $\to$ S} \\
    \midrule
    Opus 5.5      & 67\% & 54 &  8 & 6 & 20 & 19 & 1 \\
    Qwen4-Max     & 99\% & 31 &  1 & 4 & 16 & 10 & 0 \\
    Fable 5.2     & 62\% & 30 & 11 & 6 &  7 &  5 & 1 \\
    HY4           & 97\% & 24 &  0 & 1 & 13 & 10 & 0 \\
    Kimi K3.1 Pro & 95\% & 18 &  4 & 1 & 11 &  2 & 0 \\
    GPT-6.2 Astra & 18\% & 11 &  8 & 1 &  1 &  1 & 0 \\
    DeepSeek V4.1 & 78\% & 11 &  2 & 0 &  5 &  4 & 0 \\
    GPT-6.2 Sol   & 10\% & 10 &  5 & 2 &  0 &  3 & 0 \\
    GPT-6.1 Sol   & 21\% &  8 &  4 & 2 &  2 &  0 & 0 \\
    GPT-6 Astra   & 14\% &  7 &  5 & 1 &  1 &  0 & 0 \\
    \midrule
    \textbf{Total} & --- & \textbf{204} & \textbf{48 (23.5\%)} & \textbf{24 (11.8\%)} & \textbf{76 (37.3\%)} & \textbf{54 (26.5\%)} & \textbf{2 (1.0\%)} \\
    \bottomrule
  \end{tabular}
\end{table}

\subsection{Per-Level 95\% Confidence Intervals}
\label{app:l4_clock}

\Cref{tab:app_per_level} reports the full per-level bootstrap 95\% confidence intervals for all 10 models at their highest evaluated effort setting.

\begin{table}[!htbp]
  \centering
  \caption{\textbf{Per-level 95\% bootstrap confidence intervals (High/Default settings).} Values report \texttt{avg@3} (\%) with bootstrap 95\% confidence intervals across L1--L4.}
  \label{tab:app_per_level}
  \footnotesize
  \setlength{\tabcolsep}{7.5pt}
  \begin{tabular}{lcccc}
    \toprule
    \textbf{Model} & \textbf{L1 [95\% CI]} & \textbf{L2 [95\% CI]} & \textbf{L3 [95\% CI]} & \textbf{L4 [95\% CI]} \\
    \midrule
    GPT-6.2 Astra & 100.0 [100.0, 100.0] & 85.2 [72.8, 96.3] & 76.5 [61.7, 90.1] & 60.5 [43.8, 76.5] \\
    GPT-6.2 Sol   &  94.9 [87.2, 100.0]  & 69.1 [53.1, 82.7] & 61.7 [44.4, 77.8] & 34.6 [19.8, 50.6] \\
    Fable 5.2     &  84.6 [73.1, 94.9]   & 54.3 [38.3, 70.4] & 50.6 [34.6, 67.9] & 42.0 [27.2, 56.8] \\
    GPT-6 Astra   &  94.9 [87.2, 100.0]  & 55.6 [39.5, 71.6] & 48.1 [32.1, 65.4] & 32.1 [18.5, 46.9] \\
    GPT-6.1 Sol   &  82.1 [67.9, 93.6]   & 50.6 [33.3, 66.7] & 45.7 [28.4, 63.0] & 14.8 [4.9, 27.2]  \\
    Opus 5.5      &  28.2 [14.1, 43.6]   & 14.8 [4.9, 27.2]  & 22.2 [9.9, 37.0]  & 11.1 [2.5, 22.2]  \\
    Qwen4-Max     &  34.6 [19.2, 51.3]   &  8.6 [1.2, 18.5]  & 13.6 [3.7, 25.9]  & 11.1 [2.5, 22.2]  \\
    Kimi K3.1 Pro &  25.6 [11.5, 41.0]   &  6.2 [0.0, 13.6]  &  3.7 [0.0, 11.1]  &  4.9 [0.0, 12.3]  \\
    HY4           &  25.6 [11.5, 42.3]   &  4.9 [0.0, 12.3]  &  6.2 [0.0, 13.6]  &  3.7 [0.0, 9.9]   \\
    DeepSeek V4.1 &   5.1 [0.0, 14.1]    &  1.2 [0.0, 4.9]   &  2.5 [0.0, 8.6]   &  0.0 [0.0, 0.0]   \\
    \bottomrule
  \end{tabular}
\end{table}

\FloatBarrier
\section{Case Studies}
\label{app:cases}

\begin{figure}[!t]
  \centering
  \includegraphics[width=0.92\linewidth]{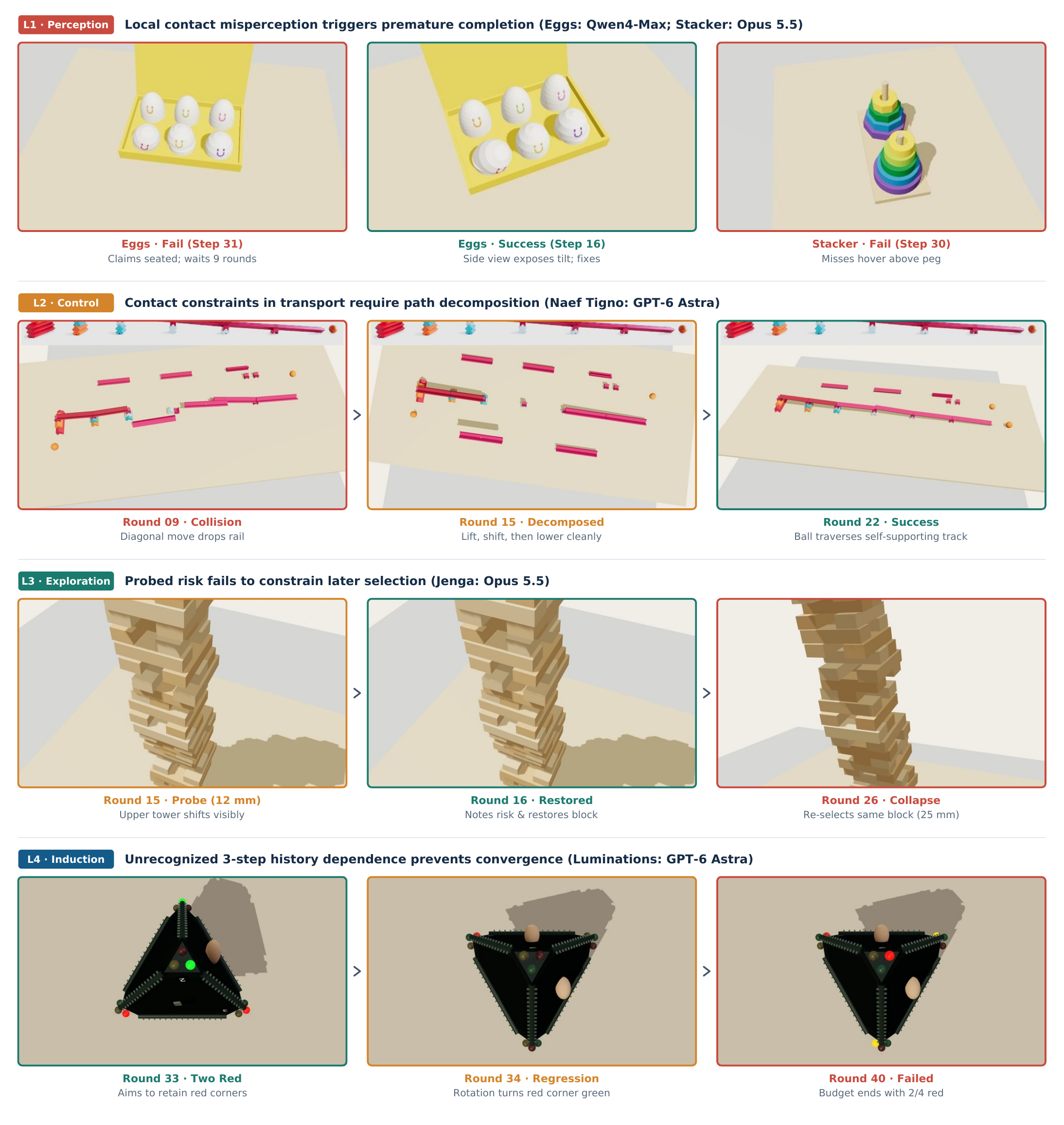}
  \caption{\textbf{Qualitative trajectory case studies across L1--L4.} Representative failure and recovery episodes at each level: \textbf{L1} local contact misperception (\textit{Eggs} and \textit{Geometric Stacker}); \textbf{L2} transport collision resolved by path decomposition (\textit{Naef Tigno}); \textbf{L3} probed risk forgotten after reset (\textit{Jenga}); and \textbf{L4} unrecognized three-step action-history dependence (\textit{Luminations}).}
  \label{fig:case_studies}
\end{figure}

\Cref{fig:case_studies} grounds the failure mechanisms of \Cref{sec:analysis} in four concrete interactive trajectories spanning L1--L4.

\noindent\textbf{L1 Perception: missed contact triggers idle waiting.}
In \textit{TOMY Hide \& Squeak Eggs}, a failed Qwen4-Max run leaves the red shell slightly tilted, declares completion at round 31, and idles through round 40 (\Cref{fig:case_studies}, Row 1 left); a paired successful run uses a side view at round 16 to spot the tilt, re-seats the shell by 8\,mm, and finishes at round 23 (Row 1 center). Even inspecting from the side can fail: in \textit{Geometric Stacker}, Opus 5.5 checks from the side at round 30 yet misses a 4.0\,mm ring hover above the peg and waits until budget exhaustion (Row 1 right).

\noindent\textbf{L2 Control: transport collisions require path decomposition.}
In \textit{Naef Tigno} (\Cref{fig:case_studies}, Row 2), GPT-6 Astra initially drags bridging rails diagonally, clipping surrounding supports and dropping the rail by round 9. Diagnosing the collision before resetting at round 11, it separates vertical lift, horizontal transfer, and descent from round 12 onward, clearing all supports to succeed at round 22.

\noindent\textbf{L3 Exploration: probed risk must stay bound to the object.}
In \textit{Jenga} (\Cref{fig:case_studies}, Row 3), Opus 5.5 test-pulls a middle block 12\,mm at round 15, sees the upper tower shift, and explicitly notes the risk while restoring it at round 16. Ten rounds and a reset later, it pulls the exact same block 25\,mm and topples the tower---showing that valid probing fails unless discovered affordances remain object-bound.

\noindent\textbf{L4 Induction: discovering rules requires tracking action history.}
In \textit{Luminations} (\Cref{fig:case_studies}, Row 4)---one of five universally unsolved tasks---each pyramid rotation updates the four corner lights based jointly on the new face \emph{and the prior three orientations}. Reaching two steady red corners at round 33, GPT-6 Astra treats each move as memoryless, flips a red corner back to green at round 34, and stalls through round 40.

\end{document}